\documentclass[a4paper,fleqn]{cas-dc}
\usepackage{CharisSIL}

\usepackage[authoryear]{natbib}
\usepackage{xcolor}
\usepackage{hyperref}
\usepackage{tabularx}
\usepackage{booktabs}
\usepackage{array}
\usepackage{makecell}
\usepackage{tikz}
\usetikzlibrary{shapes.geometric,arrows.meta,calc}

\usepackage{stfloats}
\usepackage[caption=false,font=footnotesize]{subfig}
\usepackage{float}

\hypersetup{
    colorlinks=true,
    citecolor=blue,
    linkcolor=blue,
    urlcolor=blue
}

\makeatletter
\def\sectionfont{\rmfamily\normalsize\bfseries}
\def\ssectionfont{\rmfamily\normalsize\mdseries\itshape}
\def\sssectionfont{\rmfamily\normalsize\mdseries\itshape}
\renewcommand\section{\@startsection{section}{1}{\z@}%
    {15pt \@plus 3\p@ \@minus 3\p@}{8pt}%
    {\sectionfont\raggedright}}
\renewcommand\subsection{\@startsection{subsection}{2}{\z@}%
    {12pt \@plus 3\p@ \@minus 2\p@}{6pt}%
    {\ssectionfont\raggedright}}
\renewcommand\subsubsection{\@startsection{subsubsection}{3}{\z@}%
    {12pt \@plus 1\p@ \@minus .3\p@}{6pt}%
    {\sssectionfont\raggedright}}
\makeatother

\ExplSyntaxOn
\cs_set:Npn \__make_fig_caption:nn #1#2
{
  \l_fig_align_tl
  \skip_vertical:N \l_fig_abovecap_skip
  \setbox\cascaptionbox=\hbox{\rmfamily\small\textbf{#1.}~#2}
  \ifdim\the\wd\cascaptionbox<\dim_use:N \l_fig_width_dim\relax
    \parbox{ \l_fig_width_dim }
      {\unskip\ignorespaces\hfil\rmfamily\small\textbf{#1.}~#2\hfil\par }
  \else
    \parbox{ \l_fig_width_dim }
      {\rightskip=0pt\unskip\ignorespaces\rmfamily\small\textbf{#1.}~#2\par }
  \fi
  \skip_vertical:N \l_fig_belowcap_skip
}
\cs_set:Npn \__make_tbl_caption:nn #1#2
{
  \l_tbl_align_tl
  \skip_vertical:N \l_tbl_abovecap_skip
  {\parbox{ \dimexpr(\l_tbl_width_dim) }
    {\rightskip=0pt\rmfamily\small\textbf{#1}\par#2\par\vskip4pt }}
  \skip_vertical:N \l_tbl_belowcap_skip
}
\RenewDocumentCommand \firstname {}
  { \color{black} \seq_use:Nn \l_stm_au_seq { ~ } }
\cs_set:Npn \__first_footerline:
{
  \group_begin:
  \small
  \sffamily
  \ifnum\theblind>0\relax
  \else
	\__short_authors: :~
  \fi
  { \rmfamily \itshape Preprint}
  \group_end:
}
\ExplSyntaxOff
\AtBeginEnvironment{tabularx}{\rmfamily}

\def\tsc#1{\csdef{#1}{\textsc{\lowercase{#1}}\xspace}}
\tsc{WGM}
\tsc{QE}
\tsc{EP}
\tsc{PMS}
\tsc{BEC}
\tsc{DE}

\begin{document}
\let\WriteBookmarks\relax
\def\floatpagepagefraction{1}
\def\textpagefraction{.001}
\shorttitle{Deep Learning–Driven Crack Width Extraction}
\shortauthors{M. Vial et~al.}

\title [mode = title]{A Deep Learning Benchmark of Geometric Crack-Width Estimators for Concrete Inspection}

\author[1]{Maxime Vial}[auid=001, orcid=0009-0008-8894-2081]
\ead{mv526@bath.ac.uk}
\credit{Data curation, Writing - Original draft preparation, Investigation, Formal analysis, and Visualization}

\author[1]{Ulises {Tronco Jurado}}[orcid=0000-0002-7992-5561]
\ead{utj20@bath.ac.uk}
\credit{Conceptualization, Writing - Review \& Editing, Supervision}

\author[2]{Alejandro {Jiménez Rios}}[orcid=0000-0003-4470-255X]
\ead{ajr225@bath.ac.uk}
\credit{Conceptualization, Resources, Writing - Review \& Editing, Supervision, Funding acquisition}

\author[1,3]{Uriel Martinez-Hernandez}[orcid=0000-0002-9922-7912]
\cormark[1]
\ead{u.martinez@tec.mx; u.martinez@bath.ac.uk}
\credit{Conceptualization, Resources, Writing - Review \& Editing, Supervision, Funding acquisition}

\affiliation[1]{organization={Department of Electronic \& Electrical Engineering, University of Bath},
                addressline={Bath}, 
                postcode={BA2 7AY}, 
                country={United Kingdom}}
                
\affiliation[2]{organization={Department of Architecture \& Civil Engineering, University of Bath},
                addressline={Bath}, 
                postcode={BA2 7AY},
                country={United Kingdom}}

\affiliation[3]{organization={Tecnologico de Monterrey, School of Engineering and Sciences},
                addressline={Mexico City}, 
                postcode={14380},
                country={Mexico}}

\cortext[cor1]{Corresponding author}

\begin{abstract}
Automated crack inspection can reduce the time, subjectivity and labour associated with assessing concrete infrastructure; however, many existing approaches identify or segment cracks without converting their predictions into measurements that support engineering decisions. This study presents an integrated computer vision framework for crack classification, pixel-level segmentation, and physical width estimation, designed for computationally constrained robotic inspection systems. We evaluated three state-of-the-art lightweight image classifiers on 1,385 crack and non-crack images and selected You Only Look Once (YOLO26n-cls) based on aspects including predictive performance, model size, and computational efficiency. A U-Net trained on 998 annotated images then generated binary crack masks for geometric analysis. Four width estimation methods (area-to-length estimation, skeletonisation with the Euclidean distance transform, rotating line matrix and tangent-normal orthogonal measurement) were compared using 75 manually measured reference points from 15 crack images. Area-to-length had the lowest mean absolute error ($1.41$\,mm) and root-mean-square error (1.89 mm). The Euclidean distance transform was the best local estimator ($2.10$\,mm) achieving the lowest relative error. The pipeline was implemented in a Python interface that visualises crack predictions, segmentation masks, measurement locations and estimated widths. The results demonstrate the potential of combining lightweight deep learning with interpretable geometric analysis to support accessible and automated structural inspection.
\end{abstract}


\maketitle

\section{Introduction}
Cracks in concrete walls and asphalt surfaces are early indicators of deeper structural problems. They are the most visible manifestation of the deterioration processes that affect reinforced-concrete structures and flexible pavements. Cracks open preferential pathways for water, carbon dioxide, chlorides and other aggressive agents, accelerating the degradation of the concrete matrix and promoting the corrosion of reinforcing steel~\citep{LI2019105811,kanavaris_review_2023}. If they are not identified and treated in time, they can grow and propagate, compromising the stability of the structure. Early identification of these problems is essential for owners, engineers, and building managers. However, current inspection practice is largely manual, subjective, and time-consuming.

Among the geometric characteristics of cracks, the width is the parameter on which the structural assessment is based most directly. Codes of practice and durability models address deterioration control prescriptively, by limiting the crack widths permitted over the service life of a structure. Characteristic limits commonly lie in the order of $0.3$\,mm for reinforced-concrete members in moderate exposure, precisely because crack width governs the ingress of moisture and chlorides and hence the initiation and propagation of reinforcement corrosion~\citep{ma14113043}. However, a reliable measurement of crack width in the field is far from trivial. Inspectors typically judge widths visually against graduated comparators and translate them into coarse condition ratings. Reliability studies have quantified the subjectivity introduced through this process, which for instance, in large-scale Federal Highway Administration trials, primary-element condition ratings assigned by experienced inspection teams varied over a range of up to five rating points, with 95\% of ratings expected to vary within two points of the average and only 68\% within one point~\citep{doi:10.3141/1749-13}. More recent behavioural analyses reach the same conclusion from a different angle, showing that the probability of a defect being located is strongly conditioned by human factors such as inspector experience, access conditions and visual search strategy~\citep{LIU2023100167}. This variability propagates directly into maintenance records and repair decisions, making manual inspection campaigns not only slow and costly but also poorly reproducible.

Over the past decade, artificial intelligence (AI) has emerged as a powerful tool to help solve engineering challenges~\citep{JIANG2026116458,jimenez_rios_explainable_2024,GENG2026116302}. In particular, deep learning (DL) is considered a feasible route towards objective, repeatable crack assessment, and the field has progressed rapidly from image-level classification to dense, per-pixel measurement. DL and computer vision methods can automate crack detection, bringing reliable conversion of pixel-level crack masks into quantitative width and severity metrics. However, this remains a challenging task, especially when imaging conditions and resolution vary~\citep{Yang2020FeaturePyramid}. Our work addresses this gap by combining a U-Net segmentation backbone, four geometric width-extraction methods, and a crack-presence classifier designed for resource-constrained robots. This study adopts a human-centric approach, where DL supports structural engineers' decision-making rather than replacing them~\citep{jimenez_rios_towards_2025,jimenez_rios_towards_2024}.

In this paper we explore how these AI tools can help evaluate cracks in walls from collections of images and dataset. Several techniques,  including three lightweight classifiers, a U-Net to produce crack masks, and four geometric width estimators, were tested and compared to automatically detect cracks and estimate their width in \,mm for concrete inspection. The results indicate which of these tools is the most suitable support for early detection and maintenance planning. They also report how far the width estimates deviate from the crack widths of about $0.3$\,mm limited by durability rules. The aim is to support more accessible, low-cost technologies to monitor the built environment condition.

The remainder of this paper is organised as follows: Section
II describes the related work; Section III presents the proposed methodology. The experiments and results are described in Section IV. Sections V and VI present the discussion and conclusion, respectively.

\section{Related work}
In the domain of structural health monitoring, there are many different models and image processing techniques to automatically identify and assess cracks. 

In recent years, AI has greatly facilitated structural health monitoring due to fast inference and open-source availability. DL has been the most prominent area of advancement in this domain, with Vision Transformers (ViTs) and Convolutional Neural Networks (CNNs). For instance, the ImageNet classification approach of~\citet{krizhevsky2012imagenet} is widely considered a major paradigm shift in computer vision, allowing various models to emerge learning the structure of cracks. Thus, adequate training of CNNs has the potential to identify in milliseconds whether an image has a crack in it or not.

Recent works on crack analysis have shifted from image-level detection toward pixel-level segmentation, since engineering assessment requires the location, continuity and geometry of narrow crack regions rather than only a crack/no-crack decision. A recent survey of pavement crack segmentation highlights recognition accuracy, localisation and processing speed as distinct evaluation concerns, while current systems integrate segmentation with crack classification or quantitative characterisation~\citep{Gong_2024_A,Xu_2023_Deep,Zhang_2024_Deep}. This transition is evident in KTCAM-Net, which combines refined class-activation information, attention, feature aggregation, a hybrid loss and boundary refinement, and in DeepCrackAT, which learns multi-scale crack representations~\citep{Al_Huda_2023_A,Lin_2023_DeepCrackAT}. Related CNN designs, including CrackDenseLinkNet and an automatic concrete-infrastructure segmentation pipeline, emphasise dense feature reuse and end-to-end pixel prediction~\citep{Manjunatha_2023_CrackDenseLinkNet,Chen_2023_Automatic}. These studies establish semantic segmentation as the main interface between visual inspection and downstream geometric assessment.

A central difficulty is that crack pixels are sparse, low-contrast and easily confused with joints, shadows, stains and surface texture. Recent work therefore combines multi-scale context, attention and explicit structural constraints instead of relying on a standard encoder-decoder alone. CrackFormer models longer-range relationships using a transformer architecture, whereas MCL-CrackNet uses multilevel contrastive learning and augmented concrete-crack model that learns better representations to suppress background interference~\citep{Liu_2023_CrackFormer,Shi_2023_MCLCrackNet,Lang_2024_Augmented}. Hybrid CNN-transformer networks pursue the same goal from a complementary perspective: dual-path and dual-encoder designs preserve local edge detail while using global context to improve continuity under complex backgrounds~\citep{Wang_2024_Dualpath,Wang_2025_Dualencoder}. Robustness-oriented designs such as MixCrackNet, and two-stage encoder-decoder systems such as TSPCS-net, show that accurate segmentation depends on both discriminative feature extraction and progressive recovery of thin crack structures~\citep{Zhang_2024_Network,Yue_2025_TSPCSnet}.

Accuracy alone is insufficient for field deployment, which motivates lightweight and task-filtering pipelines. Guo et al. first separate crack-containing images and apply a transformer-based pixel detector, while Song et al. use positive-sample augmentation within a three-stage pavement-analysis framework~\citep{Guo_2024_A,Song_2024_A}. RepCrack employs structural re-parameterisation to reconcile training capacity with efficient inference, and recent YOLO-based works target autonomous surface-crack identification in concrete~\citep{Ni_2025_RepCrack,Liang_2024_Autonomous}. Xu et al. explicitly combine real-time detection, segmentation and qualification, showing that practical inspection systems must balance segmentation quality with throughput and deployability rather than optimise overlap metrics in isolation~\citep{Xu_2023_Deep}. Federated inspection provides another deployment direction with Wu et al. training a lightweight crack-segmentation model collaboratively across construction robots without centralising local defect images~\citep{Wu_2024_A}. These approaches move the literature from isolated benchmark models toward complete and resource-aware inspection workflows.

For structural assessment, segmentation masks must be converted into physically meaningful quantities. Wang et al. combine contrast-limited adaptive histogram equalisation with DeepLabv3+ to support crack detection and quantification, while the two-stream boundary-aware network couples semantic segmentation with an edge branch to retain high-resolution crack boundaries~\citep{Wang_2023_Advanced,Liu_2023_TwoStream}. UAV-transformer inspection extends this pipeline to remote concrete structures, and binocular vision combined with an improved DeepLabv3+ converts segmented pixels into metric crack-width estimates~\citep{Ding_2023_Crack,Chen_2023_Research}. More recent tunnel work integrates YOLO-based segmentation with pixel grouping to estimate crack length and width, demonstrating the value of a single detection-measurement workflow~\citep{Yang_2024_Deep}. Beyond visible width, Laxman et al. combine DL and machine learning (ML) models to detect reinforced-concrete cracks and predict crack depth, broadening automated assessment from two-dimensional appearance to severity-related properties~\citep{Laxman_2023_Automated}.

Despite these advances, three limitations remain. First, many methods are evaluated on a small number of curated datasets, so strong within-dataset scores do not necessarily demonstrate transfer across materials, cameras, illumination conditions and crack-width ranges. The literature continues to identify background noise, data imbalance and computational complexity as unresolved concerns~\citep{Gong_2024_A}. Second, multi-stage systems may improve efficiency or measurement interpretability, but errors propagate from image filtering and segmentation into skeletonisation, boundary localisation and width conversion~\citep{Guo_2024_A,Wang_2023_Advanced,Chen_2023_Research}. Third, the literature often reports segmentation overlap, runtime or geometric error separately, making it difficult to determine whether a model is simultaneously accurate, efficient and reliable. Accordingly, a convincing study should benchmark several architecture families under an identical leakage-free data split, report boundary- and region-sensitive segmentation metrics, measure computational cost, and validate geometric estimates against calibrated ground truth. This framing creates a clear research gap for a reproducible pipeline that connects segmentation quality to crack-width accuracy under realistic acquisition variation.

While DL in structural defect detection has traditionally relied on CNNs, recent advancements have shifted toward Transformer-based architectures. Originally introduced by~\citet{vaswani2017attention} for natural language processing, the self-attention mechanism eliminates sequential or purely local constraints by computing global dependencies across inputs. By leveraging self-attention, ViTs can capture long-range contextual features, dynamically weighing the continuity, path, and structural context of a crack rather than evaluating localised pixel anomalies in isolation. This global awareness is critical for accurately classifying the structural severity of the detected fissures.

In this work, the U-Net architecture in~\citet{ronneberger2015unet} was adopted for data processing with the proposed pipeline. We also employed Canny edge detection~\citep{canny1986computational}, Sobel~\citep{sobel1968isotropic}, and Scharr filters~\citep{scharr2000optimale} for detecting edges of cracks based on a binary mask. These methods use a different approach to segmentation by using mathematical functions that identify areas where neighbouring pixels are brighter than others.

\section{Methodology}
The research proposes a framework for automatic crack detection, segmentation, and width measurement on wall surfaces. A graphical user interface (GUI) has been developed for intuitive and user-friendly crack detection and width measurement. Our methodology consists mainly of the following three phases:
\begin{itemize}
    \item Developing a crack detection and segmentation DL model using online datasets of concrete cracks.
    \item Image preprocessing and augmentation techniques were used to increase the accuracy during training and prevent overfitting.
    \item Crack width measurement using four different methods: area divided by length, skeletonisation plus Euclidean distance transform (EDT), rotating line matrix (RLM) and orthogonal edge.
\end{itemize}

\begin{table}[!t]
    \centering
    \caption{Public data sources used to assemble the \textit{Crack-detection-dataset} (1,385 images, 70/20/10 training/validation/test split) for binary crack/non-crack classification.}
    \label{tbl1}
    \small
    \setlength{\tabcolsep}{4pt}
    \renewcommand{\arraystretch}{1.15}
    \begin{tabularx}{\linewidth}{@{} >{\raggedright\arraybackslash}X l l @{}}
    \toprule
    \textbf{Dataset source} & \textbf{Image type} & \textbf{Reference} \\
    \midrule
    Concrete Crack Images for Segmentation & crack       & \citet{xie2022sparse} \\
    Concrete Structural Defect Imaging     & wall, crack & \citet{Programmer3ConcreteDefectKaggle} \\
    Dataset of Cracks on DIC Images        & crack       & \citet{Rezaie2020} \\
    SDNET2018                              & wall, crack & \citet{Dorafshan2018SDNET2018} \\
    Roboflow Universe Crack Dataset        & crack       & \citet{crack-bphdr_dataset} \\
    \bottomrule
    \end{tabularx}
\end{table}

The framework is implemented in a pipeline coded in Python. It takes in an image, alongside its metadata and camera specifications used to take the photo (detailed in Section~\ref{sec:geomdata}). The pipeline automatically classifies the image as crack or no crack using the YOLO26n-cls model. Then, it applies the U-Net model to semantically segment the crack image into a binary mask. The last step of the pipeline uses the binary mask to calculate the crack width. This pipeline is executed seamlessly as soon as a new image is chosen.

This research uses seven publicly available sources to create three main datasets for the experiments and analysis of our proposed pipeline: 1) the ``\textit{Crack-detection-dataset}'', 2) ``\textit{segmentation}'' and 3) ``\textit{measured}'' for training, validation and testing processes for detection, segmentation and measurement of cracks.

\subsection{Dataset for crack detection model}
The first dataset named ``\textit{Crack-detection-dataset}'', assembled for systematic detection of cracks, comprises 1,385 images split into 70/20/10 for training, validation, and testing, respectively.

The objective for the dataset gathering was to have an equal ratio of cracks and walls, but in practice some wall images were very similar and would not represent the full breadth of all wall types. Overfitting was prevented by making sure that no duplicate crack or wall images were present in the folders before the training process started. When adding new crack images to the dataset, cracks that were centred, clearly visible, and free of shadows or blur were deliberately chosen, while others were excluded. This process was used to ensure that the model learned representative crack features rather than outlier details that rarely occur in real conditions. Table~\ref{tbl1} shows the sources and image types used to create the~\textit{Crack-detection-dataset}.

\subsection{Dataset for segmentation model}
The second dataset named ``\textit{segmentation}'' was assembled to be able to create binary masks from the images that were detected as cracks when implemented in the pipeline. This dataset contains 998 images split into 70/15/15 for training, validation and test folders, respectively. Table~\ref{tbl2} shows the sources and types of images used to create ``\textit{segmentation}''.

\begin{table}[!t]
    \centering
    \caption{Public data sources used to assemble the \textit{segmentation} dataset (998 crack images with pixel-level ground-truth masks, 70/15/15 training/validation/test split) used to train the U-Net crack segmentation model.}
    \label{tbl2}
    \small
    \setlength{\tabcolsep}{4pt}
    \renewcommand{\arraystretch}{1.15}
    \begin{tabularx}{\linewidth}{@{} >{\raggedright\arraybackslash}X l l @{}}
    \toprule
    \textbf{Dataset source} & \textbf{Image type} & \textbf{Reference} \\
    \midrule
    DeepCrack                       & crack, mask & \citet{liu2019deepcrack} \\
    Dataset of Cracks on DIC Images & crack, mask & \citet{Rezaie2020} \\
    \bottomrule
    \end{tabularx}
\end{table}

\subsection{Dataset for geometric feature extraction}
\label{sec:geomdata}
The third dataset named ``\textit{measured}'' was assembled to calculate the crack width of the binary mask based on the camera specifications that captured the cracks. The specifications used were: 1) focal length, 2) sensor width, 3) sensor height, 4) distance, 5) image resolution width, and 6) image resolution height. The data were taken from the dataset of~\citet{pradhan_sarlo_2025}. We added the camera specifications to this dataset, allowing us to get a \,mm per pixel value for every crack. This dataset contains 15 crack images with their corresponding binary masks. To ensure fair testing, non-cracked images were added to make sure the model does not accept any image as a crack.

Four different methods were applied to the dataset:
The area-to-length method (Method A) provided a simple global estimate and had the lowest computational complexity. However, because it represented each crack using a single average width, it was less effective at describing local variations and irregular crack geometry. The skeleton and Euclidean distance transform method (Method B) produced local width estimates along the crack centreline and therefore represented variations in crack thickness more effectively, although its measurements remained sensitive to segmentation noise and skeleton branches. The rotating line matrix (RLM) method \citep[Method C;][]{geometry_guided_crack2026} examined several orientations around each measurement point, making it better suited to cracks with changing directions, but it required more computation and could overestimate width when the search line was not perpendicular to the local crack direction. Finally, the tangent-normal orthogonal method (Method D) estimated the local crack orientation and measured the distance between the two boundaries along its normal. This gave a geometrically meaningful local measurement, but its reliability depended strongly on accurate skeletonisation and orientation estimation. 

Pixel length is converted with the pinhole scale:
\begin{equation}
\label{eq:scale}
s = \frac{w_{\mathrm{s}}}{N_x}\,\frac{Z}{f},
\end{equation}

\noindent where \(w_{\mathrm{s}}\) is the sensor width, \(N_x\) the image width in pixels, \(Z\) the camera-to-surface distance and \(f\) the focal length. For a predicted mask of area \(A\) and skeleton length \(L\), both in pixels, Method A returns one width, \(\hat{w}_{\mathrm{A}}=sA/L\). Method B takes the skeleton pixel \(s^{\ast}\) nearest a manual point and returns \(\hat{w}_{\mathrm{B}}=2s\,D(s^{\ast})\), where \(D\) is the Euclidean distance transform. Method C returns the shortest mask chord through the point, scaled by \(s\), and omits the point when no chord exists~\citep{geometry_guided_crack2026}. Method D measures the mask along the normal to the local skeleton tangent and scales that length by \(s\). 

\begin{table}[!t]
    \centering
    \caption{Architecture and deployment characteristics of the three
             lightweight classification models evaluated for crack detection:
             model family, input resolution, number of parameters, file size
             and GPU inference latency.}
    \label{tbl3}

    \small
    \setlength{\tabcolsep}{4pt}
    \renewcommand{\arraystretch}{1.15}

    \begin{tabularx}{\linewidth}{
        @{} l *{3}{>{\raggedright\arraybackslash}X} @{}
    }
        \toprule
        \textbf{Characteristic}
        & \textbf{ConvNeXt-Tiny}
        & \textbf{YOLO26n-cls}
        & \makecell[l]{\textbf{MobileNetV4-}\\\textbf{Conv-Small}} \\
        \midrule

        Family
        & ConvNeXt CNN
        & Ultralytics classifier
        & MobileNetV4 CNN \\

        Input size (px)
        & \(224 \times 224\)
        & \(224 \times 224\)
        & \makecell[l]{\(224 \times 224\) train\\
                       \(256 \times 256\) test} \\

        Parameters (M)
        & 28.6
        & 2.8
        & 3.8 \\

        Model size (MB)
        & 109
        & 5.5
        & 28 \\

        T4 latency (ms)
        & \(\approx 4.2\)
        & \(\approx 1.1\)
        & 1.5 \\

        \bottomrule
    \end{tabularx}

    \vspace{4pt}
    \begin{minipage}{\linewidth}
        \rmfamily\footnotesize
        \textit{Notes:} All models use ImageNet-1k pretraining.
        Latencies are reported for TensorRT on an NVIDIA T4 GPU.
        Ultralytics reports 71.4\% top-1 accuracy
        for YOLO26n-cls. Google Researchers report 73.8\% top-1 accuracy for MobileNet-V4-Conv-Small. Meta AI report 82.1\% ImageNet top-1 accuracy on ConvNeXt-Tiny.
    \end{minipage}
\end{table}

\subsection{Crack detection model selection}
\label{sec:modelselection}
The goal of the selection was to find a model that was lightweight, compute-efficient, and low-latency. The available models were evaluated and the ones that offered the best training results, in terms of accuracy, precision, recall, F1 score, ROC AUC and AP defined below in Eqs.~\ref{eq:acc}--\ref{eq:ap}, were selected. This process involved training three different CNN models: YOLO26n-cls, MobileNetV4-Conv-Small and ConvNeXt-Tiny. They are all lightweight CNN-based methods optimised for efficient image classification, but they have distinct architectural philosophies. While ConvNeXt-Tiny modernises traditional CNNs by adapting the macro-designs and large kernels of vision transformers for high-fidelity scalability, MobileNetV4 relies on hardware-agnostic neural architecture search and introduces universal inverted bottlenecks paired with multi-query attention to maximise efficiency across mobile processors. Meanwhile, YOLO26n-cls differs by operating as a specialised classification variant of the Ultralytics YOLO26 detection pipeline, utilising native end-to-end framework optimisations, modern MuSGD optimisation, and Progressive Loss Balancing (ProgLoss) to excel in real-time inference environments. Although they are similar in application, they vary in size, as shown in Table~\ref{tbl3}: YOLO26n-cls has approximately ten times fewer parameters than ConvNeXt-Tiny (2.8\,M versus 28.6\,M), a model file roughly twenty times smaller (5.5\,MB versus 109\,MB) and the lowest reported inference latency, with MobileNetV4-conv-small lying between the two.

\begin{figure}
	\centering
	\includegraphics[width=1\columnwidth]{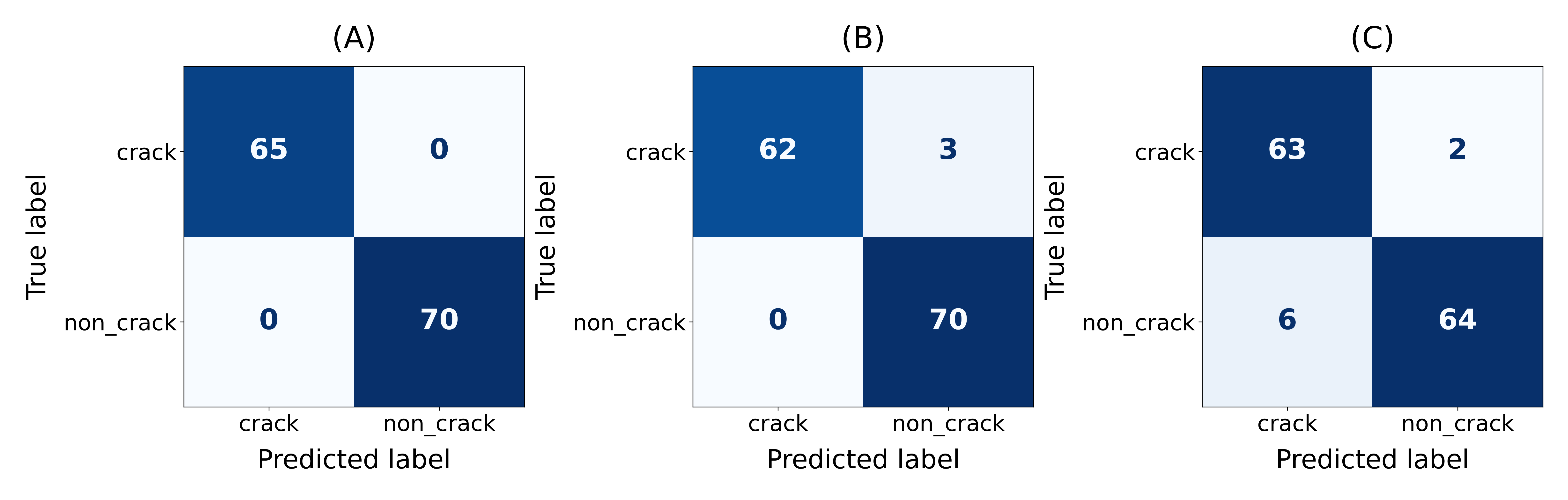}
    \vspace{-6mm}
	\caption{Confusion matrices on the held-out test set for (A) ConvNeXt-Tiny, (B) YOLO26n-cls, and (C) MobileNetV4-Conv-Small, using default decision thresholds. Rows show the true class and columns the predicted class, with crack as the positive class.}
	\label{FIG:confusion}
\end{figure}

To compare the classifiers, crack is treated as the positive class and non-crack as the negative class. Every test image falls into one of four outcomes: a true positive (\(TP\)) is a crack image correctly classified as crack; a true negative (\(TN\)) is a non-crack image correctly classified as non-crack; a false positive (\(FP\)) is a non-crack image wrongly flagged as crack (a false alarm); and a false negative (\(FN\)) is a crack image wrongly classified as non-crack (a missed crack). These four counts form the confusion matrices shown in Fig.~\ref{FIG:confusion}. The accuracy, precision, recall and F1 metrics derived from these counts are described below.

Accuracy (Eq.~\ref{eq:acc}) is the proportion of all test images that are classified correctly. It gives an intuitive overall measure of performance, but it can be misleading when the classes are imbalanced, since a model that favours the majority class can still obtain a high accuracy. This metric is obtained as follows:

\begin{equation}
\label{eq:acc}
\mathrm{Accuracy} = \frac{TP+TN}{TP+TN+FP+FN}.
\end{equation}

Precision (Eq.~\ref{eq:prec}) is the number of images predicted as crack that actually contain a crack. High precision means few false alarms. Precision is obtain as follows:

\begin{equation}
\label{eq:prec}
\mathrm{Precision} = \frac{TP}{TP+FP}.
\end{equation}

Recall (Eq.~\ref{eq:rec}), also known as sensitivity or true positive rate (\(TPR\)), is the rate of actual crack images that the model detects. In a structural inspection context, recall is the most safety-critical metric, because a false negative corresponds to damage that goes unreported. This metric is calculated as follows:

\begin{equation}
\label{eq:rec}
\mathrm{Recall} = TPR = \frac{TP}{TP+FN}
\end{equation}

Since precision and recall usually trade off against each other, the F1 score (Eq.~\ref{eq:f1}) combines them into a single value through their harmonic mean. It is high only when both false alarms and missed cracks are rare, and, unlike accuracy, it does not reward correct classification of the negative class. The F1 score metric is obtained as follows:

\begin{equation}
\label{eq:f1}
F_1 = \frac{2\,\mathrm{Precision}\cdot\mathrm{Recall}}{\mathrm{Precision}+\mathrm{Recall}} = \frac{2TP}{2TP+FP+FN}
\end{equation}

The four metrics above are computed at a single decision threshold \(\tau\) applied to the predicted crack probability, here each model's default threshold. To evaluate the models independently of this choice, two ranking-based metrics are also reported. The receiver operating characteristic (ROC) curve \(TPR\) against the false positive rate (Eq.~\ref{eq:fpr}) as \(\tau\) is swept from 1 to 0:
\begin{equation}
\label{eq:fpr}
FPR = \frac{FP}{FP+TN}
\end{equation}
and the area under this curve (Eq.~\ref{eq:auc}) summarises it in one number:
\begin{equation}
\label{eq:auc}
\mathrm{ROC\ AUC} = \int_{0}^{1} TPR \; d(FPR)
\end{equation}

\begin{figure}
	\centering
	\includegraphics[width=2.5in]{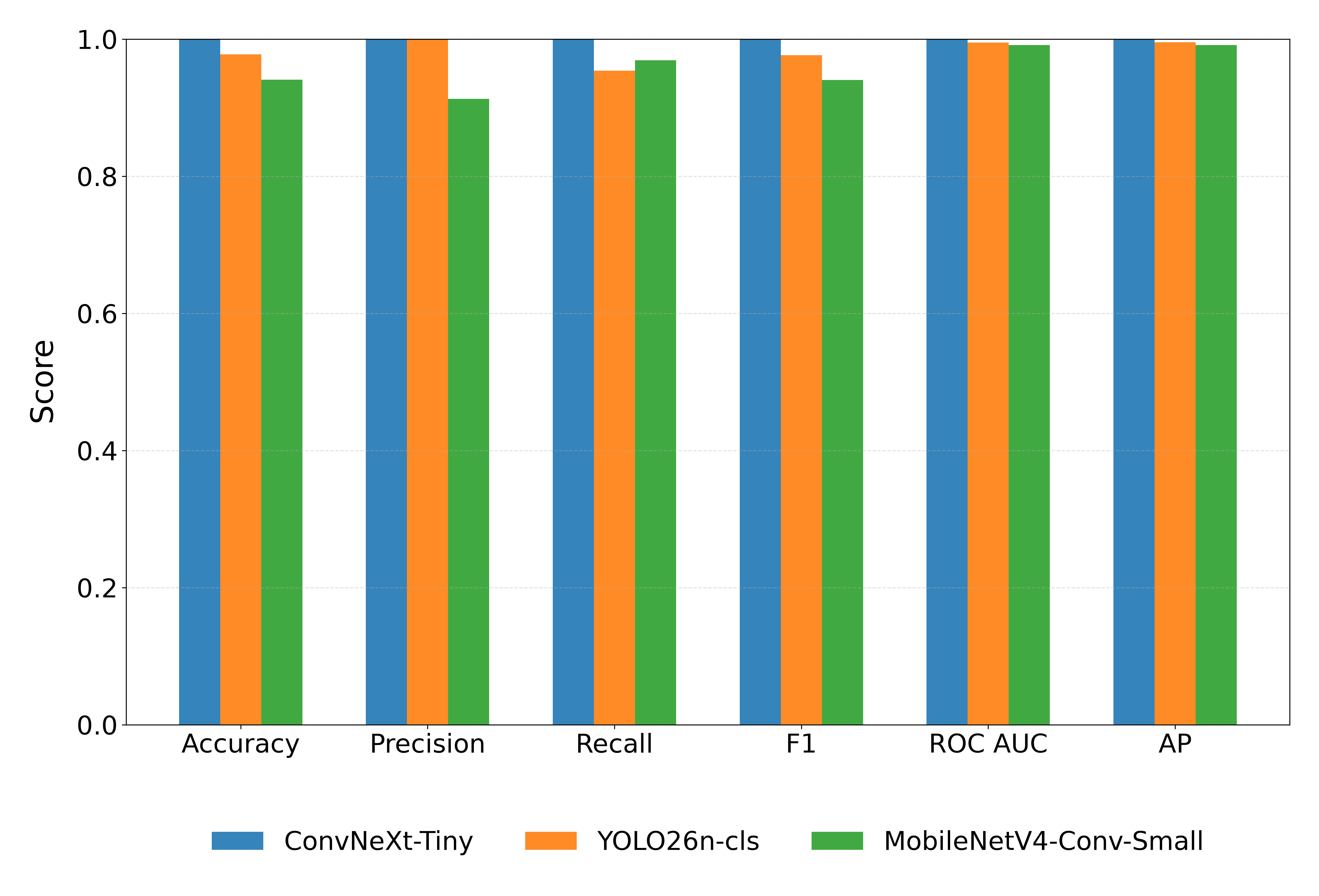}
    \vspace{-4mm}
	\caption{Metrics comparison of crack classification models.}
	\label{FIG:metrics}
\end{figure}

The ROC AUC equals the probability that a randomly chosen crack image receives a higher crack score than a randomly chosen non-crack image; a value of 0.5 corresponds to random guessing and 1 to perfect separation of the two classes. Finally, average precision (AP, Eq.~\ref{eq:ap}) summarises the precision--recall curve as the precision averaged over all recall levels, weighted by the increase in recall at each threshold \(k\):
\begin{equation}
\label{eq:ap}
\mathrm{AP} = \sum_{k} \left(R_k - R_{k-1}\right) P_k
\end{equation}
where \(P_k\) and \(R_k\) are the precision and recall at the \(k\)-th threshold. Because AP focuses on the positive class and ignores true negatives, it is more informative than ROC AUC when crack images are in the minority. Fig.~\ref{FIG:metrics} shows the output metrics from ConvNeXt-Tiny, YOLO26n-cls and MobileNetV4-Conv-Small.

\begin{figure}
	\centering
	\includegraphics[width=2.10in]{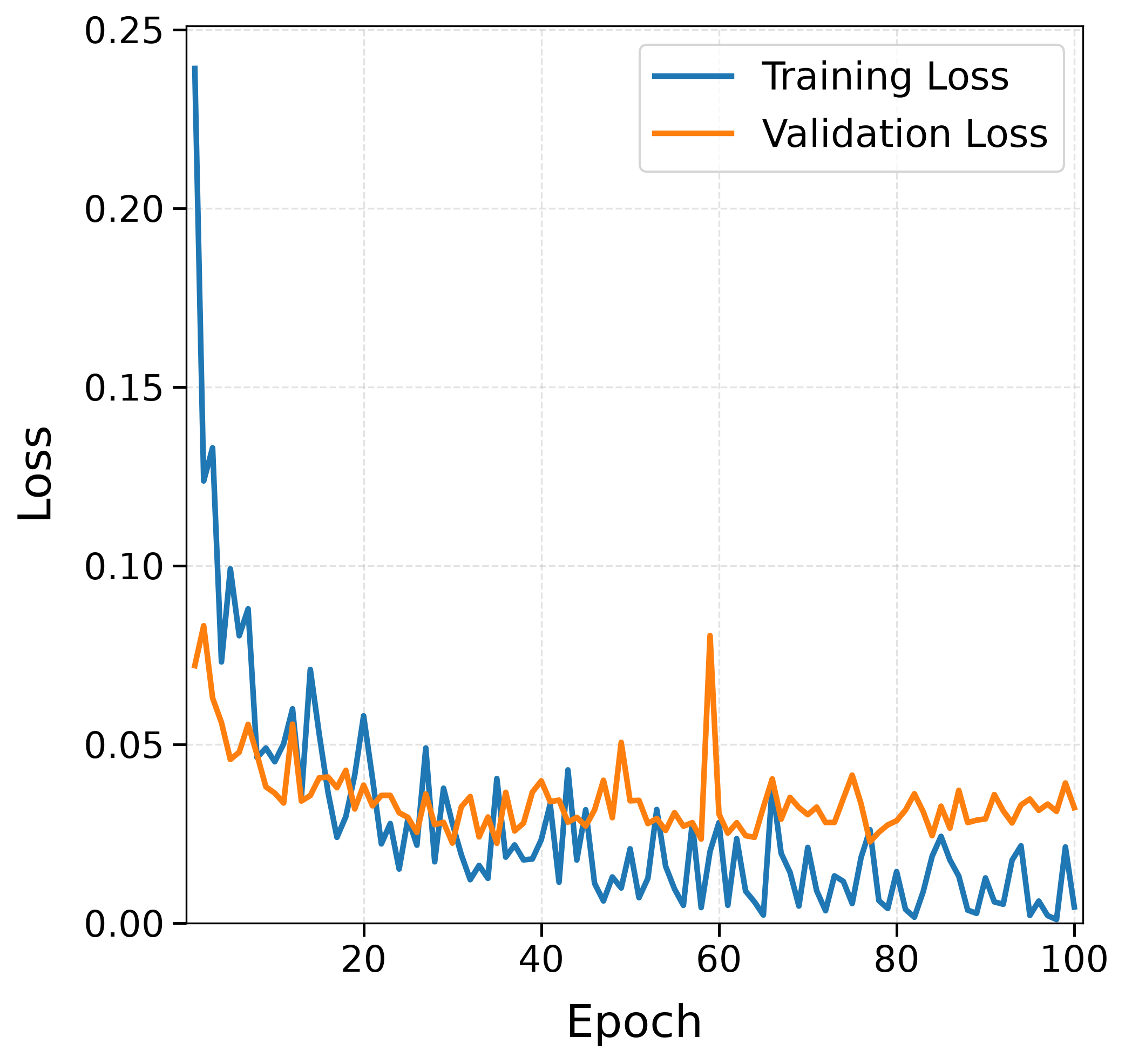}
    \vspace{-3mm}
	\caption{Training and validation loss graph of YOLO26n-cls with preprocessing over 100 epochs.}
	\label{FIG:Yolo26n_trainingCurves}
\end{figure}

All three models were trained for 20 epochs, and the results reported in this comparison come from this number of epochs. YOLO26n-cls was additionally trained for 100 epochs, because it was important to observe how the validation loss behaves after both the training and validation losses have decreased (see Fig.~\ref{FIG:Yolo26n_trainingCurves}). Every model was trained with a preprocessing step randomly applying flipping, rotation, cutout, blurring, contrast, and colour jitter operations. The predefined preprocessing techniques involved greyscaling all the images and making sure there were no data leaks between any folders. ConvNeXt-Tiny obtained the highest scores across all metrics. YOLO26n-cls achieved perfect precision with a slightly lower recall, meaning that its few errors were missed cracks rather than false alarms, while MobileNetV4-Conv-Small obtained a higher recall than YOLO26n-cls but the lowest precision, accuracy and F1 score of the three models. All three models reached ROC AUC and AP values close to 1, indicating that they separate crack and non-crack images well when the decision threshold is varied.

The YOLO26n-cls model was selected as it is the second-best model in the metrics comparison (Fig.~\ref{FIG:metrics}) while being the lightest in parameters, file size and inference latency (Table~\ref{tbl3}). The small performance margin of ConvNeXt-Tiny does not justify a model that is roughly ten times larger for deployment on a resource-constrained robotic platform.

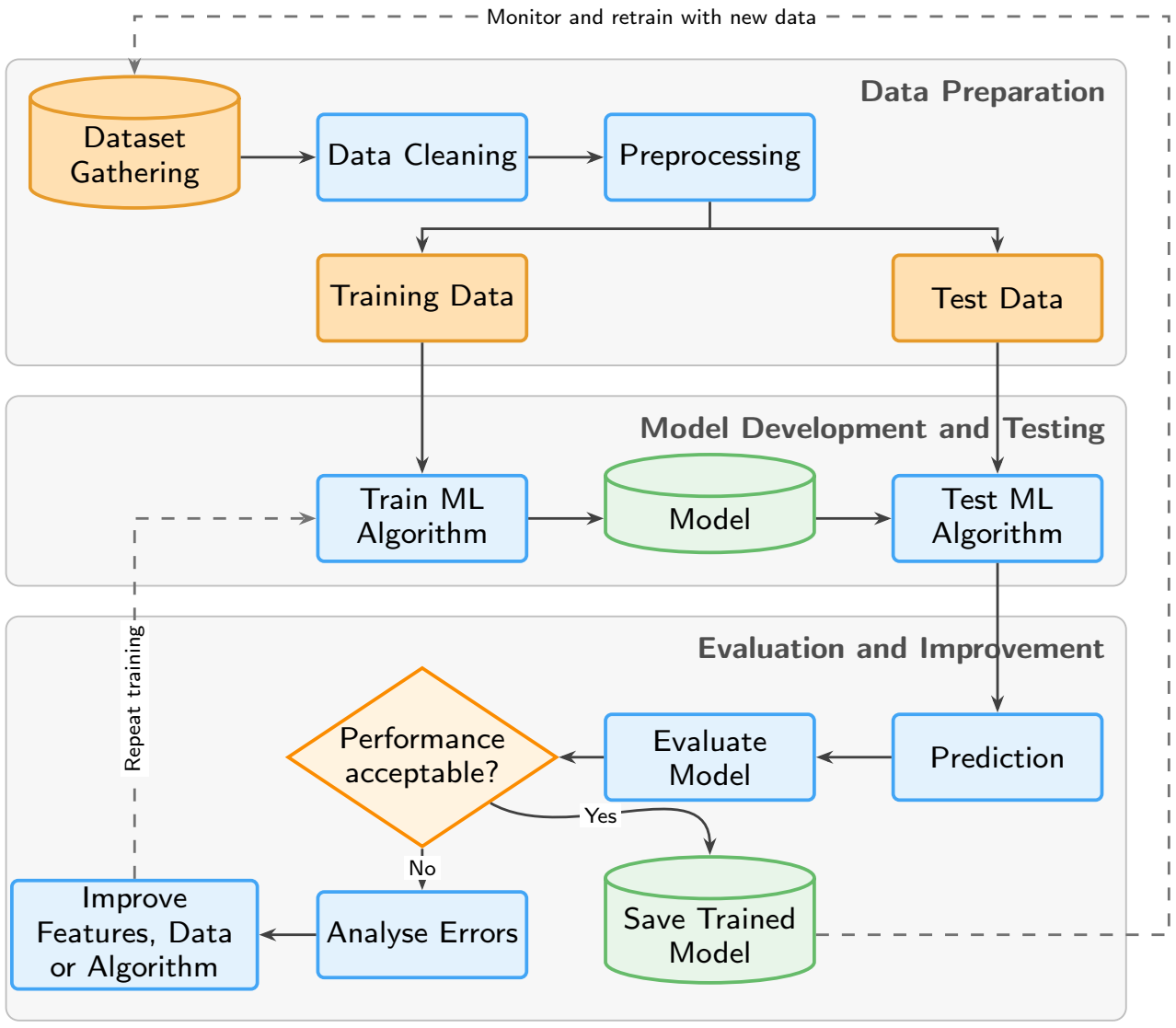
\begin{figure}
	\centering
	\definecolor{mlDataFill}{HTML}{FFE0B2}\definecolor{mlDataLine}{HTML}{E69A2A}
	\definecolor{mlProcFill}{HTML}{E3F2FD}\definecolor{mlProcLine}{HTML}{42A5F5}
	\definecolor{mlModelFill}{HTML}{E8F5E9}\definecolor{mlModelLine}{HTML}{66BB6A}
	\definecolor{mlDecFill}{HTML}{FFF3E0}\definecolor{mlDecLine}{HTML}{FB8C00}
	\resizebox{\columnwidth}{!}{%
	\begin{tikzpicture}[
		font=\sffamily\scriptsize,
		>={Stealth[length=4pt]},
		box/.style={draw, rounded corners=1.5pt, line width=0.8pt, minimum width=17mm,
			minimum height=7mm, text width=16mm, align=center, inner sep=1.5pt},
		data/.style={box, fill=mlDataFill, draw=mlDataLine},
		process/.style={box, fill=mlProcFill, draw=mlProcLine},
		cyl/.style={cylinder, shape border rotate=90, aspect=0.2, line width=0.8pt,
			minimum width=17mm, minimum height=8mm, text width=16mm, align=center, inner sep=1.5pt},
		datastore/.style={cyl, fill=mlDataFill, draw=mlDataLine},
		model/.style={cyl, fill=mlModelFill, draw=mlModelLine},
		decision/.style={diamond, aspect=1.5, line width=0.8pt, fill=mlDecFill, draw=mlDecLine,
			align=center, inner sep=0.5pt},
		flow/.style={->, line width=0.6pt, draw=black!75},
		loop/.style={->, dashed, line width=0.6pt, draw=black!55},
		lbl/.style={font=\sffamily\tiny, fill=white, inner sep=1pt},
		stage/.style={draw=black!25, fill=black!3, rounded corners=3pt},
		stagelabel/.style={font=\sffamily\scriptsize\bfseries, text=black!70, anchor=north east},
	]
		\def\ca{1.0}\def\cb{3.35}\def\cc{5.7}\def\cd{8.05}
		\def\ra{0}\def\rb{-1.15}\def\rc{-2.95}\def\rd{-4.9}\def\re{-6.35}

		\draw[stage] (-0.05,0.8)  rectangle (9.1,-1.7);
		\node[stagelabel] at (9.05,0.75)  {Data Preparation};
		\draw[stage] (-0.05,-1.95) rectangle (9.1,-3.5);
		\node[stagelabel] at (9.05,-2.0)  {Model Development and Testing};
		\draw[stage] (-0.05,-3.75) rectangle (9.1,-7.05);
		\node[stagelabel] at (9.05,-3.8)  {Evaluation and Improvement};

		\node[datastore] (A) at (\ca,\ra) {Dataset Gathering};
		\node[process]   (B) at (\cb,\ra) {Data Cleaning};
		\node[process]   (C) at (\cc,\ra) {Preprocessing};
		\node[data]      (D) at (\cb,\rb) {Training Data};
		\node[data]      (E) at (\cd,\rb) {Test Data};

		\node[process] (F) at (\cb,\rc) {Train ML Algorithm};
		\node[model]   (G) at (\cc,\rc) {Model};
		\node[process] (H) at (\cd,\rc) {Test ML Algorithm};

		\node[process]  (I) at (\cd,\rd) {Prediction};
		\node[process]  (J) at (\cc,\rd) {Evaluate Model};
		\node[decision] (K) at (\cb,\rd) {Performance\\acceptable?};
		\node[model]    (L) at (\cc,\re) {Save Trained Model};
		\node[process]  (M) at (\cb,\re) {Analyse Errors};
		\node[process, text width=19mm] (N) at (\ca,\re) {Improve Features, Data or Algorithm};

		\draw[flow] (A) -- (B);
		\draw[flow] (B) -- (C);
		\draw[flow] (C.south) -- ++(0,-0.22) coordinate (fork) -| (D.north);
		\draw[flow] (fork) -| (E.north);
		\draw[flow] (D) -- (F);
		\draw[flow] (E) -- (H);
		\draw[flow] (F) -- (G);
		\draw[flow] (G) -- (H);
		\draw[flow] (H) -- (I);
		\draw[flow] (I) -- (J);
		\draw[flow] (J) -- (K);
		\draw[flow] (K.south) -- node[lbl, pos=0.45] {No} (M.north);
		\draw[flow] (K.south east) to[out=-30, in=90] node[lbl, pos=0.4] {Yes} (L.north);
		\draw[flow] (M) -- (N);

		\draw[loop] (N.north) -- (\ca,\rc)
			node[lbl, pos=0.5, rotate=90] {Repeat training} -- (F.west);
		\draw[loop] (L.east) -- (9.45,\re) -- (9.45,1.15) -- (\ca,1.15)
			node[lbl, pos=0.5] {Monitor and retrain with new data} -- (A.north);
	\end{tikzpicture}}
    \vspace{-5mm}
	\caption{The lifecycle of ML model training.}
	\label{FIG:lifecycle}
    \vspace{-2mm}
\end{figure}

This lifecycle, shown in Fig.~\ref{FIG:lifecycle}, was used for the training process of all the models that were explored in the work. This ensures that the best model version was always saved. When overfitting or decreased accuracy was observed, the dataset was thoroughly reviewed, and corrective measures were applied, including preprocessing adjustments and data augmentation.

Following the selection of the crack classification model (Section~\ref{sec:modelselection}), a segmentation model was selected. The U-Net has been chosen due to its best compromise between performance and computing efficiency. During the model training, all the images were resized to 512$\times$512 since this is the resolution used for training the U-Net model. For preprocessing, random greyscale, rotation, flipping, colour normalisation, elastic transformation, cropping, brightness and contrast jitter, blurring and Gaussian noise were applied. A significant amount of augmentation was applied to the data due to limited memory for training. To maximise the feasibility of our dataset, the data was augmented as much as possible. Furthermore, the preprocessing amount was adjusted to avoid underfitting the results or even a drop in accuracy.

\subsection{Crack detection and segmentation model architecture}
\begin{figure}
	\centering
	\includegraphics[width=1\columnwidth]{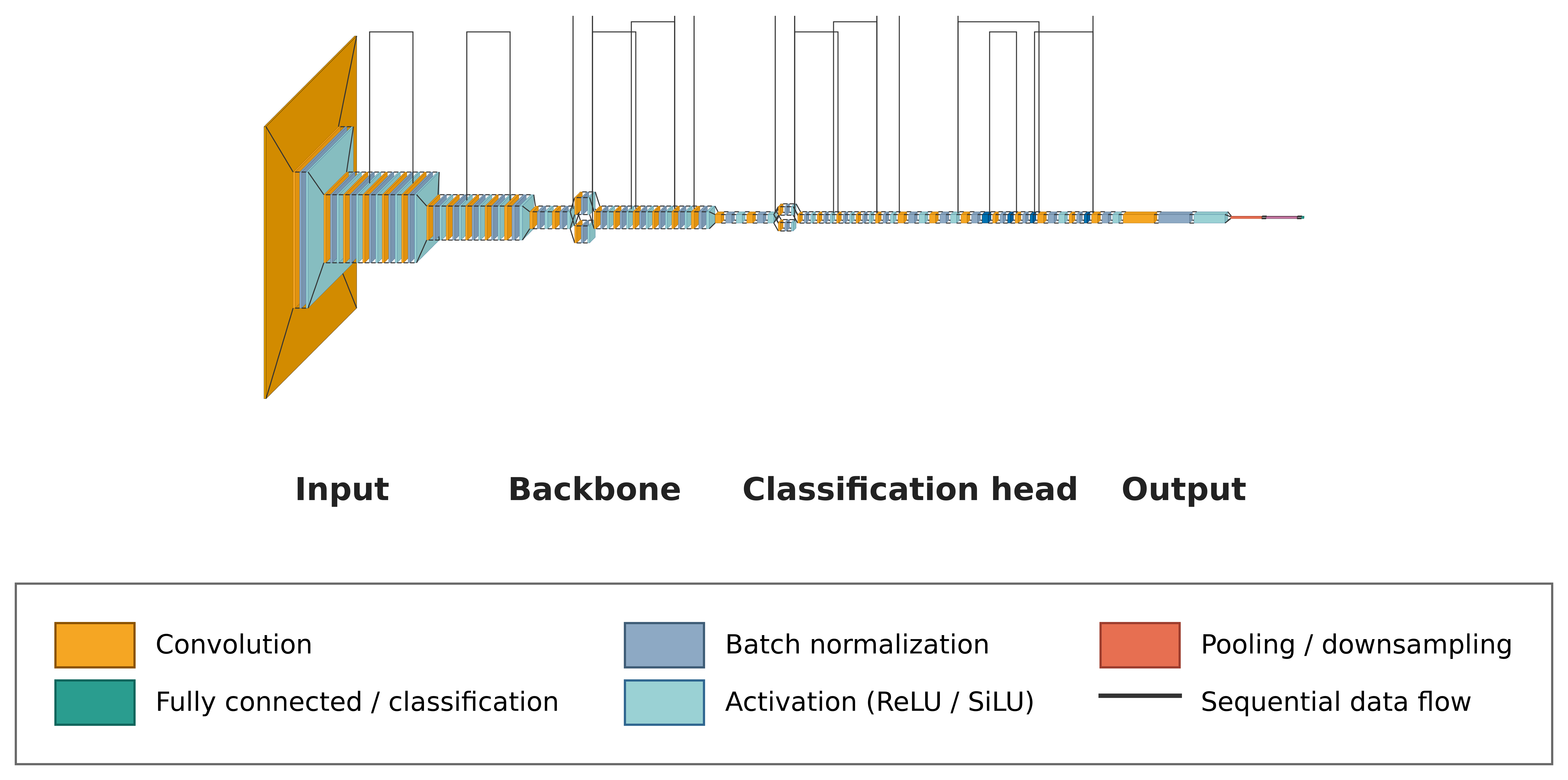}
    \vspace{-6mm}
	\caption{YOLO26n-cls classification model architecture graph.}
	\label{FIG:Yolo26n_architecture}
    \vspace{-2mm}
\end{figure}

\begin{figure}
	\centering
	\includegraphics[width=1\columnwidth]{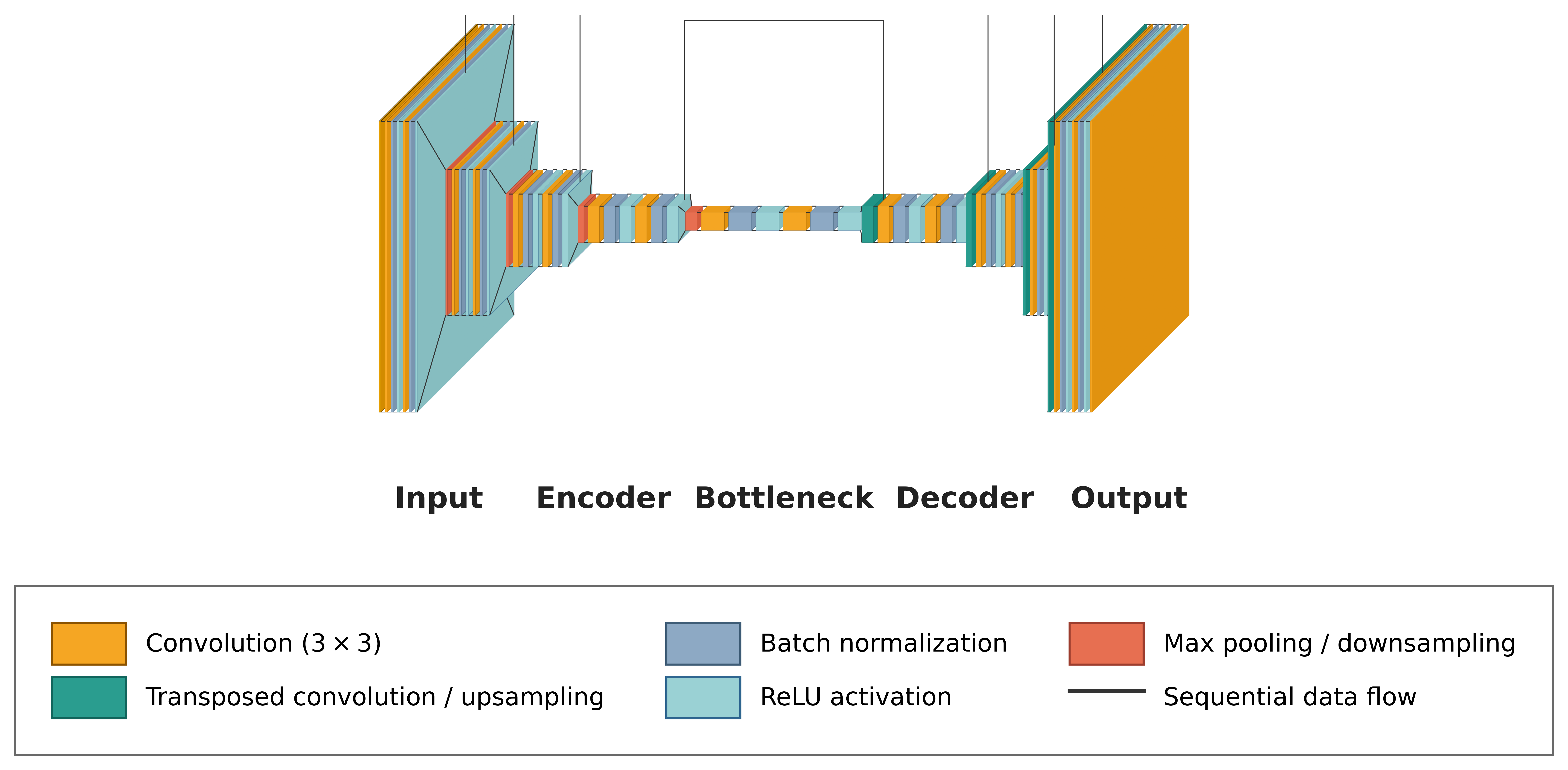}
    \vspace{-6mm}
	\caption{U-Net segmentation model architecture graph.}
	\label{FIG:UNet_architecture}
    \vspace{-2mm}
\end{figure}

To showcase the chosen models for crack classification and segmentation, architecture visualisations were derived using the Python Torchview library~\citep{kurttutan_torchview}. The YOLO26n-cls and U-Net models are derived from DL architectures, specifically neural network methods. The resulting models are shown in Fig.~\ref{FIG:Yolo26n_architecture} for YOLO26n-cls and Fig.~\ref{FIG:UNet_architecture} for U-Net.

YOLO26n-cls is a lightweight image-classification network that processes an input image through a compact convolutional backbone to learn increasingly abstract visual features. Its classification head transforms the final feature maps, applies global average pooling to obtain one feature vector per image, and uses a linear layer with softmax probabilities to predict the image class. As the nano-scale member of the YOLO26 family, it prioritises computational efficiency and deployability. However, the work in~\citet{jocher2026yolo26} states that the classification variant reuses the standard Ultralytics classification head, therefore, innovations such as NMS-free prediction, DFL removal, progressive loss and STAL apply primarily to detection rather than to the classifier itself.

U-Net is a fully convolutional encoder–decoder network for pixel-wise image segmentation. The contracting path repeatedly applies convolutions and downsampling to capture semantic context, while the symmetric expanding path upsamples these features to reconstruct a dense segmentation mask. Skip connections concatenate encoder features with decoder features at corresponding resolutions, preserving fine spatial and boundary information that would otherwise be lost during downsampling. Its key innovation is the combination of global context with precise localisation in an end-to-end architecture that could be trained effectively from relatively few annotated images through extensive data augmentation \citep{ronneberger2015unet}.

\section{Experiments and results}
The bar plot in Fig.~\ref{FIG:metrics} summarises the metrics defined in Eqs.~\ref{eq:acc}--\ref{eq:ap} obtained from the evaluation of the three classification models on the held-out test set, and the corresponding confusion matrices are shown in Fig.~\ref{FIG:confusion}. The rows correspond to the true class and the columns to the predicted class, with crack treated as the positive class. The training and validation loss curves of the selected YOLO26n-cls model, trained with the preprocessing described above, are shown in Fig.~\ref{FIG:Yolo26n_trainingCurves}; its test-set performance in terms of Eqs.~\ref{eq:acc}--\ref{eq:ap} is reported in Figs.~\ref{FIG:confusion} and~\ref{FIG:metrics}.

\begin{figure}
	\centering
	\includegraphics[width=3.0in, clip=true, trim=1mm 1mm 1mm 1mm]{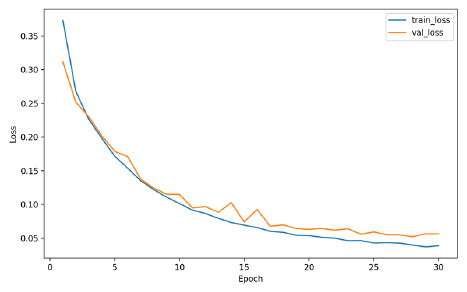}
    \vspace{-2mm}
	\caption{Training and validation loss of the U-Net segmentation model over 30 epochs on the \textit{segmentation} dataset.}
	\label{FIG:UNet_trainingLoss}
    \vspace{-2mm}
\end{figure}

\begin{figure}
	\centering
	\includegraphics[scale=0.170]{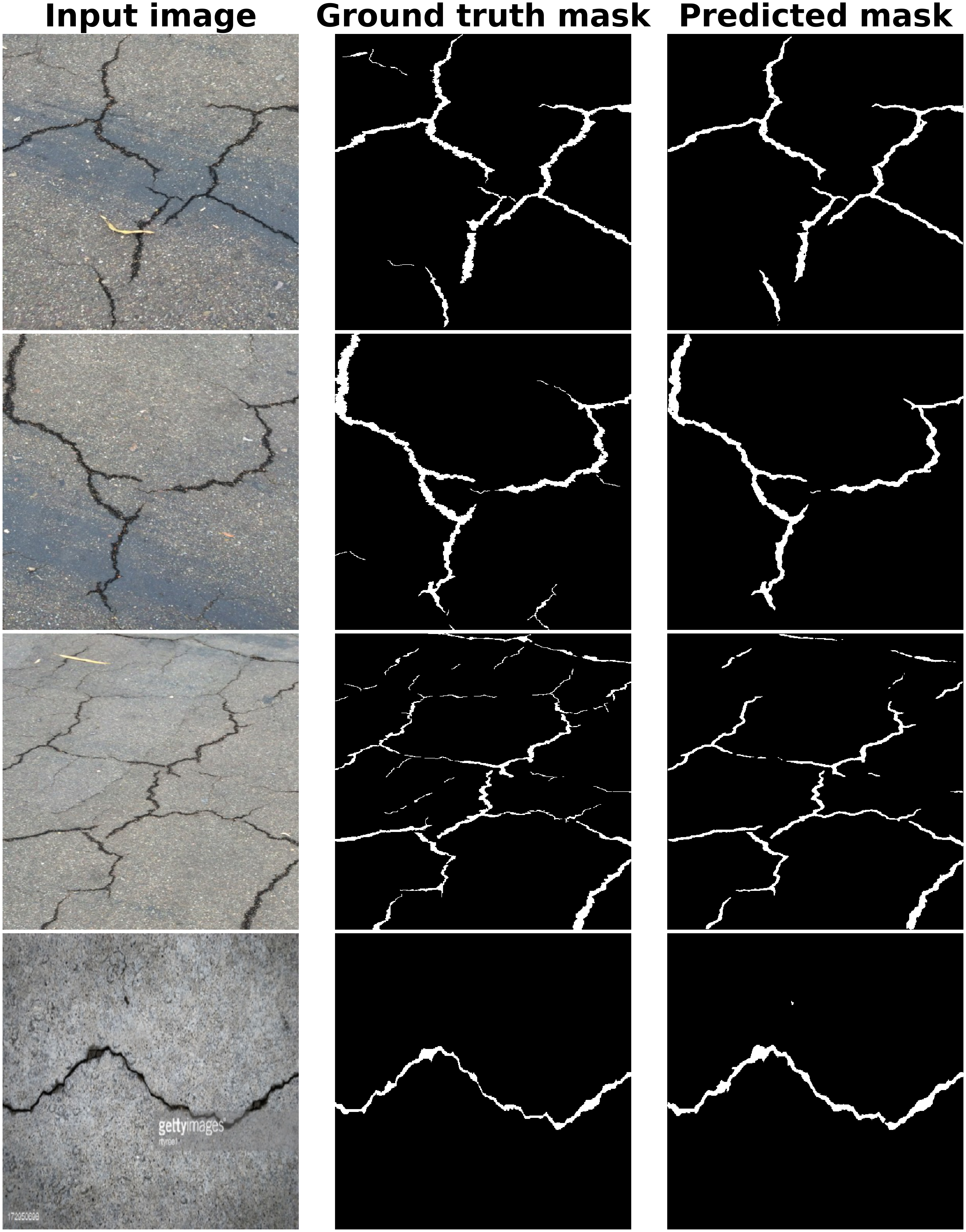}
    \vspace{-1mm}
	\caption{Illustration showing input images, ground truth masks, and U-Net segmentation predictions. White pixels represent cracks; black pixels represent background.}
	\label{FIG:UNet_segmentationPredCap}
    \vspace{-2mm}
\end{figure}

Fig.~\ref{FIG:UNet_trainingLoss} shows the training and validation loss of the U-Net over 30 epochs on the \textit{segmentation} dataset (Table~\ref{tbl2}). Both curves decrease steeply during the first ten epochs, from approximately 0.37 (training) and 0.31 (validation) to around 0.10, after which convergence becomes more gradual. The validation loss fluctuates slightly between epochs 11 and 17, which is consistent with the strong stochastic augmentation applied during training, and then plateaus at about 0.05--0.06, while the training loss continues to decrease to roughly 0.04. The small and stable gap between the two curves indicates that the augmentation strategy was effective in limiting overfitting, and that further training would yield only marginal improvements.

\begin{figure*}[t]
	\centering
    \subfloat[]{\includegraphics[width=1.72in]{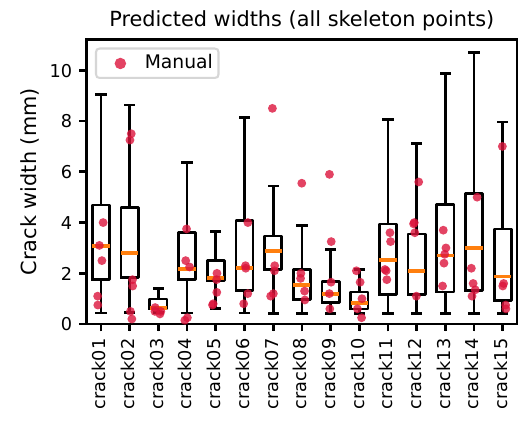}}
    \subfloat[]{\includegraphics[width=1.72in]{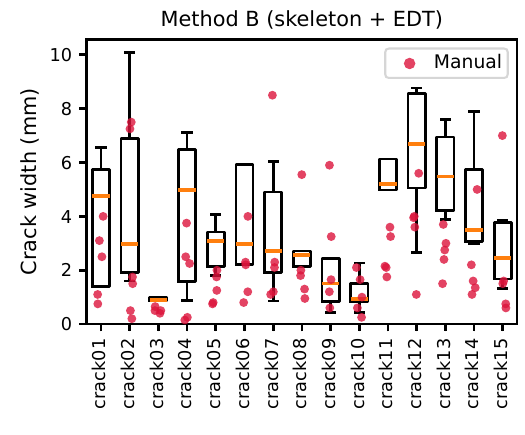}}
    \subfloat[]{\includegraphics[width=1.72in]{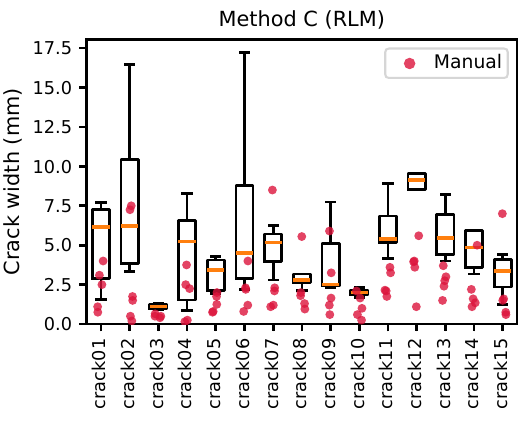}}
    \subfloat[]{\includegraphics[width=1.72in]{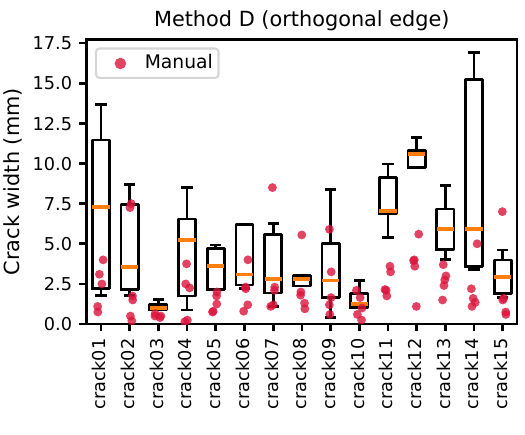}}
    \vspace{-2mm}
	\caption{Width measurement method comparison box plots with manual measurements overlaid (red dots): (a) predicted widths at all skeleton points, (b) Method B (skeleton + EDT), (c) Method C (RLM), and (d) Method D (orthogonal edge).}
	\label{FIG:WidthMeasurementResults}
    \vspace{-3mm}
\end{figure*}

\begin{figure*}[t]
    \subfloat[]{\includegraphics[width=1.72in]{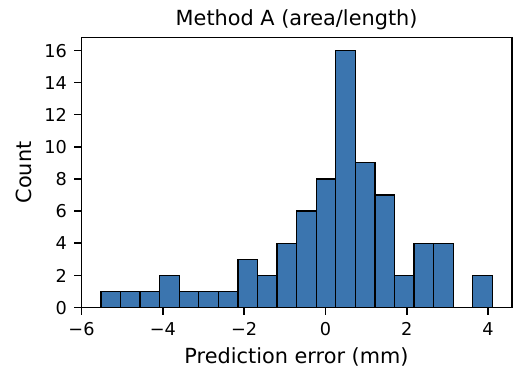}}
    \subfloat[]{\includegraphics[width=1.72in]{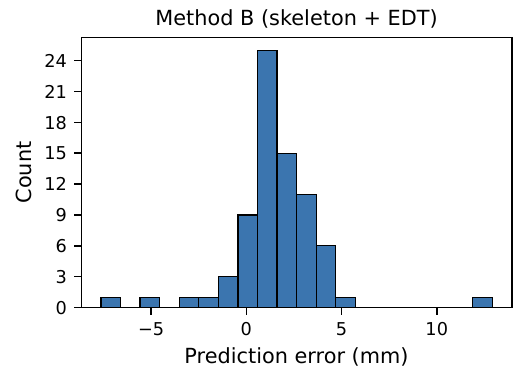}}
    \subfloat[]{\includegraphics[width=1.72in]{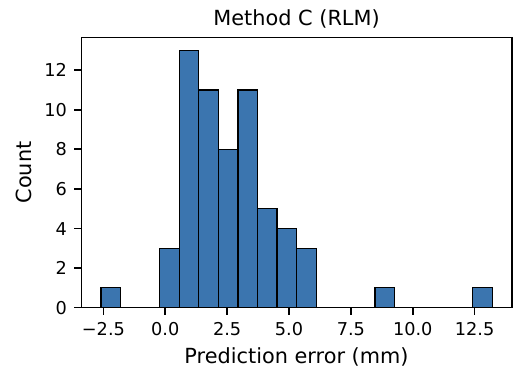}}
    \subfloat[]{\includegraphics[width=1.72in]{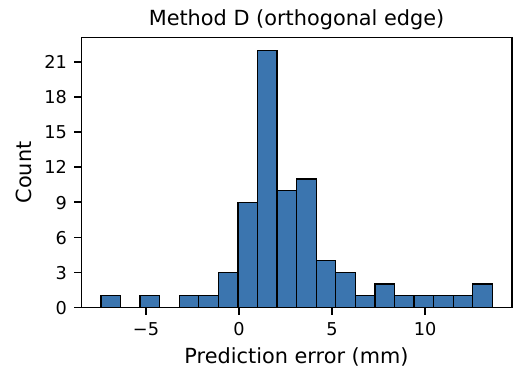}}
    \vspace{-2mm}
	\caption{Width measurement method comparison prediction error histogram (predicted minus manual width): (a) Method A (area/length), (b) Method B (skeleton + EDT), (c) Method C (RLM), and (d) Method D (orthogonal edge).}
	\label{FIG:WidthError}
    \vspace{-3mm}
\end{figure*}

This model has been tested on a restricted dataset and is not representative of real-world performance. Testing the model on other sources of data is essential to assess the accuracy of a DL segmentation model. Fig.~\ref{FIG:UNet_segmentationPredCap} shows an example of the segmentation outputs in its final form, compared to the image processing-derived binary mask.

As the results of the segmentation model were satisfactory, the focus shifted to extracting structural metrics from the cracks. The metric considered to be one of the most relevant in terms of structural engineering is the crack opening width. This metric can indicate the level of deterioration of a wall based on the size in millimetres of that opening.
Initially, an implementation of a logistic regression model that would predict the width in millimetres of the crack was investigated, but very large amounts of images with metadata, measurements, and labels were needed, which were not available. Geometric feature extraction, commonly referred to as the image-processing approach, was chosen instead because it does not require large amounts of data and can be more accurate when implemented carefully. Four different methods were benchmarked against each other using the \citet{pradhan_sarlo_2025} ``Crack Quantification ROIs Dataset''.
Fig.~\ref{FIG:WidthMeasurementResults} shows the results of the methods applied on the configured dataset.


The orange line is the median geometrically calculated result for each method, and the red dots signify the real measurement points of those images taken from the dataset. Panel (a) shows the spread of the predicted widths at all skeleton points. Panels (b), (c) and (d) show the spread of Methods B, C and D. The ranking of the methods is given by Table~\ref{tbl4}. Fig.~\ref{FIG:WidthMeasurementResults} shows the spread of the predicted width against the manual readings, and Fig.~\ref{FIG:WidthError} shows the corresponding signed error, estimated minus manual. Method A is centred near zero and has the lowest mean absolute error, $1.41$\,mm. Methods B, C and D overestimate the opening. Among these estimators, Method B is the most accurate, with a mean absolute error of $2.10$\,mm.


Table~\ref{tbl4} summarises the accuracy and computational cost of the four width estimators against the manual reference measurements of the \citet{pradhan_sarlo_2025} dataset. The area-to-length method (Method A) achieved the lowest absolute errors, with a mean absolute error (MAE) of 1.41~mm and a root mean squared error (RMSE) of 1.89~mm, and it was also the fastest, processing all reference points in 3.21~s. This result must be interpreted with care: Method A assigns a single average width to the entire crack, so every reference point on a given image receives the same prediction. Its low absolute error therefore shows that the mean width is a reasonable estimate of the typical crack opening, but the method cannot locate the local maxima that matter most for structural assessment. Among the local estimators, the skeleton and Euclidean distance transform method (Method B) performed best, with an MAE of 2.10~mm, an RMSE of 2.81~mm and the lowest mean relative error of all four methods. The rotating line matrix method (Method C) and the tangent-normal orthogonal method (Method D) produced larger errors, with Method D reaching the highest RMSE (4.46~mm); this is consistent with the systematic overestimation visible in Figs.~\ref{FIG:WidthMeasurementResults} and~\ref{FIG:WidthError}, which occurs when the probing line is not perpendicular to the local crack direction. Method C could only be evaluated on 61 of the 75 reference points, because it returns no width when a reference point falls outside the predicted segmentation mask. The mean relative errors exceed 100\% for every method. This is driven by hairline cracks with manual widths of only a few tenths of a millimetre, where a single-pixel boundary error (approximately 0.2~mm at the image resolution used) already exceeds the true width, indicating that segmentation-boundary accuracy, rather than the choice of width estimator alone, limits measurement precision. Finally, Methods B--D required similar processing times (15.3--15.8~s), which shows that their cost is dominated by the shared skeletonisation step rather than by the width-probing itself. Overall, Method B offers the best trade-off for a pipeline intended to report local crack openings, while Method A remains a useful low-cost global indicator.

\begin{figure}
	\centering
	\includegraphics[width=3.25in]{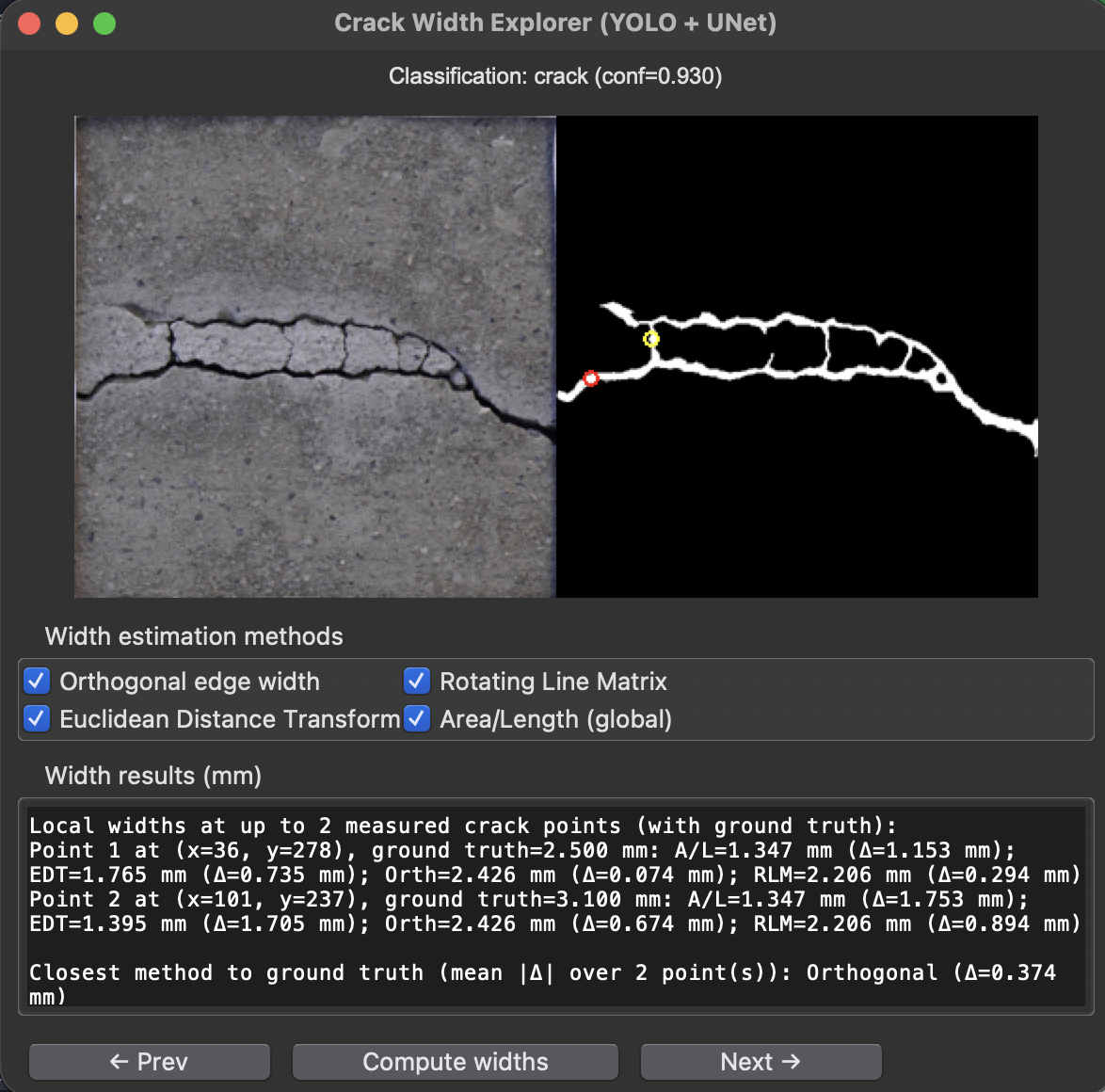}
	\caption{Crack Width Explorer user interface with multiple methods to estimate crack width.}
	\label{FIG:CrackWidthGUI}
\end{figure}

\begin{table}[htbp]
    \centering
    \caption{Accuracy and computational cost of the four geometric crack-width
             estimators against manual reference measurements: number of reference points ($n$), mean absolute error (MAE), root mean squared error (RMSE), mean relative error (MRE) and total
             processing time. Best values in bold.}
    \label{tbl4}

    \small
    \setlength{\tabcolsep}{4pt}
    \renewcommand{\arraystretch}{1.15}

    \begin{tabularx}{\linewidth}{
        @{} >{\raggedright\arraybackslash}X c c c c c @{}
    }
        \toprule
        \textbf{Method}
        & \textbf{$n$}
        & \makecell{\textbf{MAE}\\\textbf{(mm)}}
        & \makecell{\textbf{RMSE}\\\textbf{(mm)}}
        & \makecell{\textbf{MRE}\\\textbf{(\%)}}
        & \makecell{\textbf{Time}\\\textbf{(s)}} \\
        \midrule
        A (area/length)        & 75 & \textbf{1.41} & \textbf{1.89} & 148.5          & \textbf{3.21} \\
        B (skeleton + EDT)     & 75 & 2.10          & 2.81          & \textbf{126.7} & 15.36 \\
        C (RLM)                & 61 & 2.77          & 3.49          & 142.6          & 15.30 \\
        D (orthogonal edge)    & 75 & 3.26          & 4.46          & 179.4          & 15.79 \\
        \bottomrule
    \end{tabularx}
\end{table}

Fig.~\ref{FIG:CrackWidthGUI} brings crack detection, segmentation and width measurement into one Python interface, built with Tkinter and scikit-image. The display gives the classifier score on a scale from 0 to 1, the U-Net mask, and the two measurement points, marked in yellow and red on the centreline. For each selected method it reports the estimated width next to the manual reading and marks the method closest to those readings on that image. That single-image choice can differ from the ranking on the full set in Table~\ref{tbl4}.

\section{Discussion}
This study developed an integrated, deployment-oriented framework for automated surface-crack assessment, combining image classification, semantic segmentation and geometric width measurement within a single Python interface. Three lightweight classifiers, YOLO26n-cls, MobileNetV4-Conv-Small and ConvNeXt-Tiny, were evaluated for crack/non-crack recognition. YOLO26n-cls was selected because it provided the most suitable compromise between predictive performance, 
model size, computational demand and inference efficiency. The images classified as containing cracks were processed by a U-Net model to generate binary segmentation masks for quantitative geometric analysis.

The classifiers were initialised from ImageNet-1k checkpoints, which supports the crack/non-crack decision. The U-Net was trained on the masks in Table~\ref{tbl2}. Both were trained on a limited public collection, so these results do not show the full capacity of the neural networks. Further work should enlarge and vary that collection, including images of buildings in the UK. Other forms of wall deterioration could then be assessed with additional sensors, such as lidar, temperature, sonar, microwave, laser and humidity, with the aim of judging severity at low computational cost and with a short inference time.

From the four crack-width estimation approaches implemented and evaluated, area-to-length is the preferred method when a single opening per crack is sufficient. It was the most accurate in absolute terms and the least demanding to compute, but that one average cannot follow local changes along the crack. Where a local opening is required, skeletonisation with the Euclidean distance transform is the better choice: it was the most accurate of the three local estimators and had the lowest relative error. The rotating-line and tangent-normal methods were more sensitive to crack orientation, skeleton quality and the mask boundary. None of these estimates yet falls within the crack width of about $0.3$ \,mm set by durability rules for reinforced concrete in moderate exposure~\citep{ma14113043}, so the pipeline can screen an opening but cannot yet judge it against that serviceability limit. In addition, the proposed pipeline only supports a limited number of images that were captured from Virginia Tech University \citep{pradhan_sarlo_2025}. To add more images, the metadata and camera specifications are needed, which can be difficult to measure every time. To improve this pipeline, only sensor data would be used so that the crack assessment is more complete and reflective of reality.

The main contribution of this work does not propose a neural-network architecture, but a reproducible engineering pipeline that connects efficient crack recognition and pixel-level segmentation with interpretable, physically meaningful width measurements. The accompanying interface demonstrates how the individual stages can be combined into a practical tool that presents crack predictions, segmentation masks, measurement locations and estimated widths to the user. This integration helps bridge the gap between visual defect detection and the quantitative information required for structural inspection and maintenance planning.

These findings remain preliminary, because the models and the width methods were evaluated on relatively small public sets and have not been tested across materials, cameras, illumination and crack shapes. Future work aims to bring the error inside the $0.3$\,mm tolerance. Repeating the same manual points on the reference masks would show how much of the $1.41$\,mm comes from the U-Net boundary and how much from the ruler. A calibrated camera, with lens distortion removed and a pixel much smaller than $0.3$\,mm, could be used to correct the overestimation of the local distance-transform estimate. Field images with hairline cracks near the tolerance, and a check of inference on the intended hardware, would test whether the framework can support a serviceability decision for practical structural-health-monitoring applications.
 
\section{Conclusion}
This work presented a framework for automated concrete crack inspection that combines lightweight crack classification, pixel-level segmentation, and physical width estimation within an efficient pipeline suitable for robotic inspection systems. Experimental results demonstrated that YOLO26n-cls provides an effective balance between predictive performance, model size, and inference efficiency, while U-Net generates reliable crack masks that enable quantitative geometric analysis. Among the evaluated width estimation approaches, area-to-length estimation achieved the highest overall accuracy, whereas the Euclidean distance transform provided the most effective local width measurements. A key aspect of our proposed framework is its capability to convert visual crack detection into physically meaningful measurements that can support structural assessment and maintenance decisions. The accompanying software interface further demonstrates its potential as a practical inspection tool. Overall, the proposed framework helps bridge the gap between automated defect detection and engineering decision-making, offering a scalable and accessible solution for future robotic and autonomous infrastructure inspection systems where rapid, objective, and quantitative condition assessment is required.

\section*{Declaration of generative AI in the manuscript preparation process}
\vspace{-2mm}
During the preparation of this work, the authors interacted with genAI LLMs such as Perplexity and Claude to assist with idea formulation and section structuring. After using this tool, the authors reviewed and edited the content and take full responsibility for the content of the published article.

\vspace{-2mm}
\section*{Acknowledgments}
\vspace{-3mm}
This research was supported by an undergraduate summer research bursary from The Foundry: Centre for Digital, Manufacturing \& Design at the University of Bath, which also provided an equipment budget for sensing hardware.

\vspace{-2mm}
\section*{Declaration of competing interest}
\vspace{-3mm}
The authors declare that they have no known competing financial interests or personal relationships that could have appeared to influence this work.

\vspace{-2mm}
\section*{Data availability}
\vspace{-3mm}
No new data was generated in this work

\printcredits
\vspace{-3mm}

\bibliographystyle{cas-model2-names}

\bibliography{cas-refs}

\end{document}